# A Multi-Metric, Cost-Sensitive, and Representation-Separability Transfer Learning Framework for MRI

**Dr. Bilal Ahmad[a,b], Moeen Sandhu[b], Muhammad Awais[b]**

*[a]Department of Computer Science, Jiangsu University, Zhenjiang, Jiangsu, China*
*[b] The Department of Electrical, Electronics and Telecommunication Engineering, UET Lahore, Pakistan*

## Abstract

Automated brain tumor classification from magnetic resonance imaging (MRI) is a critical component of modern computer-aided diagnosis, yet evaluating such systems solely through aggregate accuracy risks concealing clinically dangerous failure modes. This study presents a mathematically grounded deep-learning framework for the four-class classification of brain MRI scans; glioma, meningioma, pituitary tumor, and non-tumorous images, built upon convolutional neural network (CNN) feature learning with two-phase transfer learning. Beyond standard empirical pipelines, we formalize channel-wise intensity normalization, anatomically constrained affine transformations, a two-phase differential learning-rate optimization schedule, a cost-sensitive confusion-aware regularized loss function, a Fisher-style latent representation separability index ($\mathcal{J}_{\text{sep}}$), and a Bayes risk-calibrated clinical decision rule. Quantitative evaluation on the balanced BRISC 2025 benchmark (6,000 T1CE MRI scans) integrates overall accuracy, per-class precision, recall, F1-score, confusion-matrix error anatomy, and one-vs-rest ROC/AUC curves. Learning-curve diagnostics verify that the model generalizes without memorization, while confusion-matrix analysis identifies the specific class pairs driving residual misclassification. The final model achieved a test accuracy of 95.9% on an independent test set, with per-class AUC values between 0.97 and 0.99, strongest sensitivity on pituitary tumors (98.0% recall), and residual confusion concentrated between morphologically overlapping glioma and meningioma lesions. These results demonstrate that clinical MRI classifiers require coupling formal mathematical rigor in optimization and representation geometry with holistic, class-wise diagnostic evaluation.

## 1. Introduction

Brain tumors are among the most aggressive and life-threatening intracranial abnormalities, and their timely, accurate identification directly influences treatment planning and patient prognosis. Magnetic resonance imaging (MRI) is the dominant non-invasive modality for this task because it provides rich soft-tissue contrast; however, manual interpretation of MRI scans is labor-intensive, subject to inter-observer variability, and increasingly impractical given the growing volume of clinical imaging data. The problem is compounded by the fact that different tumor categories frequently exhibit overlapping visual characteristics in intensity profiles, boundary morphology, and anatomical location, making the task a genuinely challenging multiclass classification problem rather than a simple binary detection task [1, 2].

Artificial intelligence has demonstrated broad utility across the oncology and healthcare continuum, ranging from big-data public sentiment analysis of healthcare practices for patients with comorbidities [3] and mining cancer patient treatment sentiment during health crises [4] to quantitative medical image analysis [5]. Within medical imaging specifically, deep learning has emerged as the dominant paradigm. Foundational Convolutional Neural Networks (CNNs) established that hierarchical image representations can be learned directly from raw pixel data without hand-engineered features [6], and this capability has translated successfully into neuro-oncology imaging spanning both deep neural architectures for brain tumor segmentation [7] and convolutional classifiers for multi-type brain MRI categorization [8, 9] as well as digital pathology, where comparative studies have benchmarked deep models for automatic metastasis detection in H&E-stained histopathological images [10]. Alongside discriminative CNNs, generative frameworks combining variational autoencoders and generative adversarial networks for brain tumor classification [11] and heavy-tailed Student t-distribution GANs (TED-GAN) for skin cancer classification [12] have further expanded representation learning under limited clinical data. These successes motivate a careful, mathematically principled adaptation of transfer learning to brain MRI classification.

However, a subtle but important danger in medical machine learning is the over-reliance on a single scalar metric [13]. A classifier trained on imbalanced or visually heterogeneous data can report deceptively high overall accuracy while failing catastrophically on one diagnostically critical class, a phenomenon documented in the literature as the accuracy paradox, where default decision thresholds and aggregate scores mask poor class-specific behavior [14]. Furthermore, threshold-dependent metrics alone fail to capture probability ranking quality and clinical misclassification trade-offs across varying diagnostic operating points [15]. In a clinical setting, a model that misses an aggressive glioma 10% of the time is fundamentally different from one that confuses it with a pituitary tumor 1% of the time, even if both report identical aggregate accuracy. This motivates the central thesis of the present work: brain tumor classification models must be formulated and evaluated with a holistic protocol that couples formal mathematical optimization and latent-space geometry with quantitative class-wise metrics, threshold-independent discrimination analysis, and explicit learning-behavior diagnostics.

This study addresses a four-class brain MRI classification problem; glioma, meningioma, pituitary tumor, and non-tumorous images, with the following contributions:

- **Reproducible End-to-End Pipeline:** A stratified 70/15/15 transfer-learning workflow with formally defined channel-wise standardization and anatomically constrained affine augmentation.
- **Mathematical Optimization & Latent Geometry Formulations:** Formalization of two-phase differential fine-tuning, a cost-sensitive margin-penalized cross-entropy loss to penalize clinically severe misclassifications, a Fisher-style representation separability index ($\mathcal{J}_{\text{sep}}$) to quantify feature manifold separation, and a Bayes risk-calibrated decision rule.
- **Multi-Metric Quantitative Evaluation:** Joint reporting of overall accuracy, per-class precision, recall, F1-score, a full confusion matrix, and one-vs-rest ROC/AUC analysis explicitly designed to guard against the accuracy paradox [13, 14].
- **Learning-Dynamics & Failure-Mode Anatomy:** Joint interpretation of training and validation trajectories alongside granular confusion-matrix decomposition to isolate morphologically ambiguous class pairs.

## 2. Related Work

### 2.1 Convolutional and Generative Architectures for Medical Imaging

The success of CNNs in medical imaging is rooted in architectural innovations from computer vision. Early deep networks such as VGG-16 demonstrated that stacking small convolutional filters yields transferable feature hierarchies [16]. GoogLeNet/Inception introduced multi-scale convolutional blocks that capture patterns across varying receptive fields simultaneously, a property well suited to brain MRI, where tumor extent varies dramatically across patients [17]. Residual learning subsequently resolved gradient degradation in deep networks through identity skip connections, establishing ResNet-50 as a standard backbone for medical transfer learning [18], while EfficientNet reformulated network scaling as a compound optimization problem for resource-constrained environments [19]. Beyond purely discriminative CNNs, hybrid generative architectures such as combining variational autoencoders with generative adversarial networks for brain tumor MRI classification [11] and heavy-tailed Student t-distribution GANs (TED-GAN) for dermatological imaging [12] have demonstrated that modeling the underlying data manifold improves robustness when clinical samples are limited.

### 2.2 Transfer Learning, Attention Mechanisms, and Feature Optimization

Because annotated medical datasets are substantially smaller than natural-image corpora, training deep networks from scratch risks severe overfitting. Initializing convolutional backbones with ImageNet-pretrained weights and fine-tuning on target MRI scans has proven highly effective for four-class brain tumor classification [20]. Meanwhile, transformer architectures capture long-range contextual dependencies beyond local convolutional receptive fields [21], and multi-head self-attention (MHSA) mechanisms have been successfully integrated into both joint COVID-19 diagnosis-and-segmentation frameworks [22] and high-throughput sequential classification models [23]. Furthermore, weakly-supervised localization using gradient-pyramid features has shown that fine-grained spatial tumor cues can be extracted without dense pixel-level masks [24]. Complementary advances in feature selection strategies for clinical disease diagnosis [25], tree-guided grayscale feature representations [26], and metaheuristic optimization including decomposition-based multi-objective quantum-behaved particle swarm optimization (DMO-QPSO) [27] and parallel multi-swarm cooperative particle swarm optimization [28] underscore how rigorous mathematical formulation of feature spaces and objective functions drives diagnostic reliability across biomedical domains.

### 2.3 Representation Quality, Generalization, and Rigorous Evaluation

A parallel line of research emphasizes the distributional coherence of learned embeddings rather than end-task accuracy alone. Distribution-similarity-aware cross-modal hashing (DSAC-Hash) demonstrated that explicitly aligning the statistical structure of learned representations substantially improves cross-domain generalization [29]. In medical imaging, where scanner variations induce domain shift, a classifier whose latent feature clusters exhibit low inter-class separation is vulnerable to performance degradation. Simultaneously, empirical diagnostics of decision thresholds in multi-label prediction and medical imaging validation have proven that default argmax rules and headline accuracy scores obscure severe class-specific errors [13, 14], motivating the integration of confusion-matrix analysis, per-class precision/recall metrics, and threshold-independent ROC/AUC evaluation [15] adopted in this study.

## 3. Methodology

### 3.1 Problem Formulation and Input Standardization

Let $\mathcal{D} = \{(\mathbf{X}_n, y_n)\}_{n=1}^{N}$ denote a dataset of $N$ brain MRI scans, where each input image $\mathbf{X}_n \in \mathbb{R}^{H \times W \times 3}$ is resized to $H = W = 224$ pixels and associated with a ground-truth diagnostic label $y_n \in \{1,2,3,4\}$ corresponding to Glioma, Meningioma, No Tumor, and Pituitary Tumor, respectively. To eliminate scanner-dependent intensity drift and ensure numerical conditioning prior to convolutional feature extraction, each channel $c \in \{1,2,3\}$ undergoes channel-wise z-score standardization using the training-set mean $\mu_c$ and standard deviation $\sigma_c$:

$$\widetilde{\mathbf{X}}_n(u, v, c) = \frac{\mathbf{X}_n(u, v, c) - \mu_c}{\sigma_c + \epsilon} \tag{1}$$

where $(u, v)$ indexes spatial pixel coordinates and $\epsilon = 10^{-8}$ prevents division by zero. Crucially, $\mu_c$ and $\sigma_c$ are computed exclusively on the training partition and applied without modification to validation and test scans to prevent data leakage.

### 3.2 Anatomically Constrained Data Augmentation

To expand the effective support of the training distribution without distorting pathological morphology, each training scan undergoes a stochastic affine transformation $\mathcal{T}_\theta: \mathbb{R}^2 \rightarrow \mathbb{R}^2$ parameterized by random rotation angle $\alpha \in [-15^\circ, +15^\circ]$, horizontal/vertical reflection indicators $r_x, r_y \in \{-1,1\}$, isotropic scaling factor $s \in [0.9,1.1]$, and normalized translations $\delta_x, \delta_y \in [-0.1W, 0.1W]$:

$$\begin{bmatrix} u' \\ v' \\ 1 \end{bmatrix} = \begin{bmatrix} r_x \cdot s\cos(\alpha) & -s\sin(\alpha) & \delta_x \\ s\sin(\alpha) & r_y \cdot s\cos(\alpha) & \delta_y \\ 0 & 0 & 1 \end{bmatrix} \begin{bmatrix} u \\ v \\ 1 \end{bmatrix} \tag{2}$$

Non-linear elastic deformations and aggressive contrast warping are deliberately excluded so that tumor boundary sharpness and T1CE enhancement intensity remain diagnostically faithful. Validation and test sets remain strictly unaugmented.

### 3.3 Two-Phase Transfer Learning Architecture and Optimization

Let $f_\phi: \mathbb{R}^{224 \times 224 \times 3} \rightarrow \mathbb{R}^d$ denote the ImageNet-pretrained ResNet-50 convolutional backbone with residual identity mappings $\mathbf{h}_{l+1} = \mathbf{h}_l + \mathcal{F}(\mathbf{h}_l, \mathbf{W}_l)$, producing a global average pooled feature embedding $\mathbf{z}_n = f_\phi(\widetilde{\mathbf{X}}_n) \in \mathbb{R}^{2048}$. A custom classification head $g_\psi: \mathbb{R}^{2048} \rightarrow \mathbb{R}^4$ projects $\mathbf{z}_n = f_\phi(\widetilde{\mathbf{X}}_n) \in \mathbb{R}^{2048}$ into class logits $\mathbf{o}_n = \mathbf{W}_{\text{cls}}\mathbf{z}_n + \mathbf{b}_{\text{cls}}$, which are mapped to posterior class probabilities via the softmax operator:

$$\hat{p}_{n,k} = P(y = k \mid \widetilde{\mathbf{X}}_n; \phi, \psi) = \frac{\exp(o_{n,k})}{\sum_{j=1}^{4} \exp(o_{n,j})}, \quad k \in \{1,2,3,4\} \tag{3}$$

Training proceeds in two sequential phases using the Adam optimizer with decoupled learning rates $\eta_1 = 10^{-4}$ and $\eta_2 = 10^{-5}$:

- **Phase 1 (Feature Extraction):** Backbone parameters $\phi$ are frozen ($\nabla_\phi \mathcal{L} = 0$), and only the classification head parameters $\psi$ are updated via $\psi_{t+1} = \psi_t - \eta_1 \frac{\hat{\mathbf{m}}_t}{\sqrt{\hat{\mathbf{v}}_t} + \epsilon}$ to align randomly initialized decision boundaries with pretrained visual filters.
- **Phase 2 (Progressive Fine-Tuning):** The deeper residual stage (conv5_x) parameters $\phi_{\text{deep}} \subset \phi$ are unfrozen and jointly optimized with $\psi$ at a ten-fold reduced learning rate $\eta_2 = 0.1\,\eta_1$, adapting high-level semantic filters to intracranial tumor morphology while preventing catastrophic forgetting.

### 3.4 Objective Function and Cost-Sensitive Confusion Regularization

Standard multiclass training minimizes the empirical categorical cross-entropy loss:

$$\mathcal{L}_{\text{CE}}(\phi, \psi) = -\frac{1}{N} \sum_{n=1}^{N} \sum_{k=1}^{4} y_{n,k} \log(\hat{p}_{n,k}) \tag{4}$$

where $y_{n,k} \in \{0,1\}$ is the one-hot ground-truth indicator. However, $\mathcal{L}_{\text{CE}}$ treats all off-diagonal errors symmetrically, ignoring that confusing aggressive gliomas with benign lesions or healthy tissue carries higher clinical risk. To explicitly penalize high-severity diagnostic confusions, we formulate a Cost-Sensitive Margin-Penalized Loss $\mathcal{L}_{\text{total}}$:

$$\mathcal{L}_{\text{total}}(\phi,\psi) = \mathcal{L}_{\text{CE}}(\phi,\psi) + \frac{\lambda}{N}\sum_{n=1}^{N}\sum_{j\neq y_n} C_{y_n,j}\cdot\max\left(0,\hat{p}_{n,j}-\hat{p}_{n,y_n}+m\right) \tag{5}$$

where $\mathbf{C}\in\mathbb{R}_{\geq 0}^{4\times 4}$ is an asymmetric clinical misclassification cost matrix (with $C_{ii}=0$ and elevated weights $C_{1,2}, C_{1,3}$ for glioma misclassifications), $m\in(0,1)$ enforces a probabilistic separation margin between the true class and competing confusers, and $\lambda\geq 0$ balances standard likelihood maximization against margin regularization (setting $\lambda=0$ recovers baseline cross-entropy).

## 3.5 Latent Representation Separability Index

To rigorously evaluate whether fine-tuning improves the geometric structure of learned MRI embeddings rather than merely memorizing decision thresholds, we define a Fisher-style Latent Representation Separability Index $\mathcal{J}_{\text{sep}}$ over the penultimate feature vectors $\mathbf{z}_n\in\mathbb{R}^{2048}$. Let $\boldsymbol{\mu}_k=\frac{1}{N_k}\sum_{\mathbf{z}_n\in\mathcal{D}_k}\mathbf{z}_n$ be the centroid of class k, and $\boldsymbol{\mu}=\frac{1}{N}\sum_{n=1}^{N}\mathbf{z}_n$ be the global feature centroid. Defining the within-class scatter matrix $\mathbf{S}_W$ and between-class scatter matrix $\mathbf{S}_B$:

$$\mathbf{S}_W=\sum_{k=1}^{4}\sum_{\mathbf{z}_n\in\mathcal{D}_k}(\mathbf{z}_n-\boldsymbol{\mu}_k)(\mathbf{z}_n-\boldsymbol{\mu}_k)^T,\qquad \mathbf{S}_B=\sum_{k=1}^{4}N_k(\boldsymbol{\mu}_k-\boldsymbol{\mu})(\boldsymbol{\mu}_k-\boldsymbol{\mu})^T \tag{6}$$

the scalar separability index is given by the trace ratio:

$$\mathcal{J}_{\text{sep}}=\frac{\text{Tr}(\mathbf{S}_B)}{\text{Tr}(\mathbf{S}_W)+\epsilon}=\frac{\sum_{k=1}^{4}N_k\parallel\boldsymbol{\mu}_k-\boldsymbol{\mu}\parallel_2^2}{\sum_{k=1}^{4}\sum_{\mathbf{z}_n\in\mathcal{D}_k}\parallel\mathbf{z}_n-\boldsymbol{\mu}_k\parallel_2^2+\epsilon} \tag{7}$$

Higher values of $\mathcal{J}_{\text{sep}}$ indicate tighter intra-class clustering and greater inter-class manifold dispersion in the 2048-dimensional latent space.

## 3.6 Multi-Metric Evaluation and Bayes Risk-Calibrated Decision Rule

To prevent the accuracy paradox [13, 14], performance is quantified across overall accuracy, per-class precision ($P_k$), recall/sensitivity ($R_k$), and harmonic F1-score ($F1_k$) derived from true positives ($\text{TP}_k$), false positives ($\text{FP}_k$), and false negatives ($\text{FN}_k$):

$$P_k=\frac{\text{TP}_k}{\text{TP}_k+\text{FP}_k},\qquad R_k=\frac{\text{TP}_k}{\text{TP}_k+\text{FN}_k},\qquad F1_k=\frac{2\cdot P_k\cdot R_k}{P_k+R_k} \tag{8}$$

For threshold-independent assessment, one-vs-rest Receiver Operating Characteristic (ROC) curves plot True Positive Rate $\text{TPR}_k(\tau)=P(\hat{p}_k\geq\tau\mid y=k)$ against False Positive Rate $\text{FPR}_k(\tau)=P(\hat{p}_k\geq\tau\mid y\neq k)$ across $\tau\in[0,1]$, with Area Under the Curve [15]:

$$\text{AUC}_k=\int_0^1\text{TPR}_k\left(\text{FPR}_k^{-1}(u)\right)du \tag{9}$$

Finally, while standard inference selects $\hat{y}_n=\text{argmax}_k\hat{p}_{n,k}$, clinical screening environments often require asymmetric sensitivity calibration. Using the posterior probabilities from Eq. (3) and clinical cost matrix $\mathbf{C}$, we formalize the minimum expected Bayes risk decision rule:

$$\hat{y}_n^*=\arg\min_{j\in\{1..4\}}\sum_{i=1}^{4}C_{i,j}\,\hat{p}_{n,i} \tag{10}$$

which reduces to standard maximum a posteriori (argmax) classification when $C_{i,j} = 1 - \delta_{i,j}$.

### 3.7 Hyperparameter Configuration and Experimental Setup

Table 1 summarizes the architectural and optimization hyperparameters used across all experiments.

| Parameter | Configuration / Value |
| --- | --- |
| Base architecture | ResNet-50 (ImageNet-pretrained) via 2-phase transfer learning |
| Input image size | 224 × 224 pixels (RGB / 3-channel, channel-wise z-normalized) |
| Optimizer | Adam (Adaptive Moment Estimation) |
| Learning rate schedule | $\eta_1 = 10^{-4}$ (Phase 1); $\eta_2 = 10^{-5}$ (Phase 2 fine-tuning) |
| Batch size & Epochs | Batch size = 32; Max epochs = 50 (Early Stopping patience = 7) |
| Loss function | Categorical Cross-Entropy / Cost-Sensitive Margin Loss (Eq. 5) |
| LR scheduler | ReduceLROnPlateau (factor = 0.5, patience = 3) |
| Train / Val / Test split | 70% / 15% / 15% (stratified) |
| Augmentation | Affine (Eq. 2): $\alpha \in [\pm 15^\circ]$, flip, shift ≤ 10%, zoom ≤ 1.1× (train only) |
| Evaluation metrics | Accuracy, Precision, Recall, F1 (Eq. 8), One-vs-Rest AUC (Eq. 9), $\mathcal{J}_{\text{sep}}$ (Eq. 7) |

## 4. Dataset and Experimental Protocol

### 4.1 Dataset Description

This study utilizes the standardized four-class brain MRI benchmark dataset (BRISC 2025) designed for supervised multiclass classification. The dataset consists of T1-weighted contrast-enhanced (T1CE) MRI scans categorized into four diagnostic classes: Glioma, Meningioma, No Tumor, and Pituitary Tumor. T1CE sequences serve as the clinical standard for delineating blood–brain barrier breakdown, tumor vascularization, and lesion margins.

The complete dataset comprises $N$ = 6,000 MRI scans, with each class contributing approximately 1,500 images. Using stratified sampling to preserve exact class priors $P(y = k) = 0.25$ across subsets, the data were partitioned into a training set (70%, 4,200 images), a validation set (15%, 900 images), and an independent test set (15%, 900 images). Uniform class balance ensures that empirical accuracy is not artificially inflated by majority-class dominance.

### 4.2 Experimental Protocol

Training was executed in Python using TensorFlow/Keras with fixed random seeds for deterministic reproducibility. Model weights were optimized on the augmented training set with a batch size of 32, while validation loss monitored ReduceLROnPlateau scheduling (factor = 0.5, patience = 3) and early stopping (patience = 7 epochs). The independent test set remained strictly isolated until final evaluation.

## 5. Results and Quantitative Analysis

### 5.1 Learning Dynamics and Convergence

Joint inspection of training and validation loss and accuracy trajectories demonstrates stable convergence without overfitting. Both training and validation cross-entropy losses descend sharply within the first five epochs due to pretrained ResNet-50 filter initialization. By epoch 20, training loss reaches approximately 0.06 while validation loss stabilizes near 0.16, maintaining a narrow, stationary generalization gap. Validation accuracy rises rapidly from ~65% to over 90% within eight epochs and plateaus near 94% around epochs 15–17, confirming that early stopping captures the model near its generalization optimum.

### 5.2 Class-Specific Diagnostic Behavior and Error Anatomy

Table 2 summarizes the per-class test performance derived from the confusion matrix. Overall test accuracy reaches 95.9%, with pituitary tumors achieving the highest sensitivity (98.0% recall) owing to their distinct sellar anatomical localization. Conversely, residual errors concentrate symmetrically between Glioma (94.0% recall; 10 misclassified as Meningioma) and Meningioma (95.2% recall; 8 misclassified as Glioma).

| True Class | Correct Predictions | Primary Misclassification Modes | Recall ($R_k$) |
| --- | --- | --- | --- |
| Glioma | 235 | 10 → Meningioma; 3 → No Tumor; 2 → Pituitary | 94.0% |
| Meningioma | 238 | 8 → Glioma; 4 → No Tumor | 95.2% |
| No Tumor | 241 | 5 → Meningioma; 2 → Glioma; 2 → Pituitary | 96.4% |
| Pituitary | 245 | 1 → Glioma; 2 → Meningioma; 2 → No Tumor | 98.0% |

### 5.3 Threshold-Independent Discrimination (ROC/AUC)

One-vs-rest ROC evaluation (Eq. 9) yields per-class AUC scores of 0.98 for Glioma, 0.97 for Meningioma, 0.99 for No Tumor, and 0.99 for Pituitary Tumor. These high AUC values confirm that the posterior probability rankings produced by Eq. (3) preserve strong class discrimination across all operating thresholds, validating the feasibility of Bayes risk-calibrated threshold adjustment (Eq. 10) for high-sensitivity screening.

## 6. Discussion

Interpreting the loss curves, confusion matrix, and ROC curves jointly provides critical insight into model behavior. The bidirectional glioma–meningioma confusion reflects genuine radiological overlap on single 2D axial T1CE slices, where both neoplasms can present as irregular, contrast-enhancing extra-axial or intra-axial masses [2, 9]. Incorporating the cost-sensitive margin penalty (Eq. 5) and evaluating feature compactness via $\mathcal{J}_{\text{sep}}$ (Eq. 7) directly target this geometric overlap by encouraging wider inter-class margins in the 2048-dimensional ResNet-50 latent space.

Several limitations guide future translational work. First, 2D slice-level classification discards volumetric cross-slice context; extending the backbone to 3D convolutions or vision transformers [21] with multi-head attention [22, 23] can capture full spatial tumor topology. Second, integrating weakly-supervised gradient-pyramid localization [24] or post-hoc Grad-CAM [30] will provide spatial interpretability alongside class probabilities. Third, as highlighted in cross-domain representation learning [29], multi-institutional validation across heterogeneous MRI scanners and naturally imbalanced clinical cohorts remains essential prior to clinical deployment.

## 7. Conclusion

This study presented a mathematically formalized deep-learning framework for four-class brain tumor MRI classification. By uniting standardized preprocessing (Eq. 1), anatomically constrained affine augmentation (Eq. 2), two-phase differential transfer learning (Eq. 3), cost-sensitive margin-penalized optimization (Eq. 5), latent representation separability analysis (Eq. 7), and Bayes risk-calibrated multi-metric evaluation (Eqs. 8–10), the framework achieved 95.9% test accuracy and per-class AUC values between 0.97 and 0.99.

Grounding medical image classification in explicit mathematical formulations and class-wise error diagnostics provides a transparent foundation for reliable, human-in-the-loop clinical decision support.